%% file: main_arxiv.tex
\documentclass[10pt,twocolumn,letterpaper]{article}

\usepackage[pagenumbers]{cvpr}   

\input{preamble}
\definecolor{cvprblue}{rgb}{0.21,0.49,0.74}
\usepackage[pagebackref,breaklinks,colorlinks,allcolors=cvprblue]{hyperref}
\usepackage{cuted}
\usepackage{caption}
\usepackage{booktabs}
\usepackage{graphicx}
\usepackage{multirow}
\usepackage{xcolor}
\usepackage{algorithm}
\usepackage{algorithmic}
\newcommand{\best}[1]{\textcolor{red}{\textbf{#1}}}
\newcommand{\second}[1]{\textcolor{blue}{#1}}

\def\confName{CVPR}
\def\confYear{2027}

\title{UniColorEdit: Unified Image Color Editing with Task-Routed Experts and Color-Aware Policy Optimization}

\author{%
{\normalsize
\renewcommand{\arraystretch}{0.90}%
\begin{tabular}{@{}c@{}}
Zhongyuan Zhang\textsuperscript{1} \enspace
Chenxi Xia\textsuperscript{2} \enspace
Zeyu Liu\textsuperscript{3} \enspace
Yifei Zhao\textsuperscript{1} \enspace
Yiwei Xie\textsuperscript{4} \\[1pt]
Bahetiyaer Bare\textsuperscript{5} \enspace
Wansen Feng\textsuperscript{5} \enspace
Han Zhang\textsuperscript{1} \enspace
Yinsheng Li\textsuperscript{1,\textdagger} \\[2pt]
{\small
\textsuperscript{1}Fudan University, China \enspace
\textsuperscript{2}Zhejiang University, China \enspace
\textsuperscript{3}Shanghai Jiao Tong University, China} \\[0pt]
{\small
\textsuperscript{4}Huazhong University of Science and Technology, China \enspace
\textsuperscript{5}vivo BlueImage Lab, vivo Mobile Communication Co., Ltd., China} \\[2pt]
{\footnotesize
Project page: \url{https://unicoloredit.github.io/}}
\end{tabular}%
}}

\begin{document}

\maketitle


\begin{strip}
    \centering
    \includegraphics[
        width=\textwidth
    ]{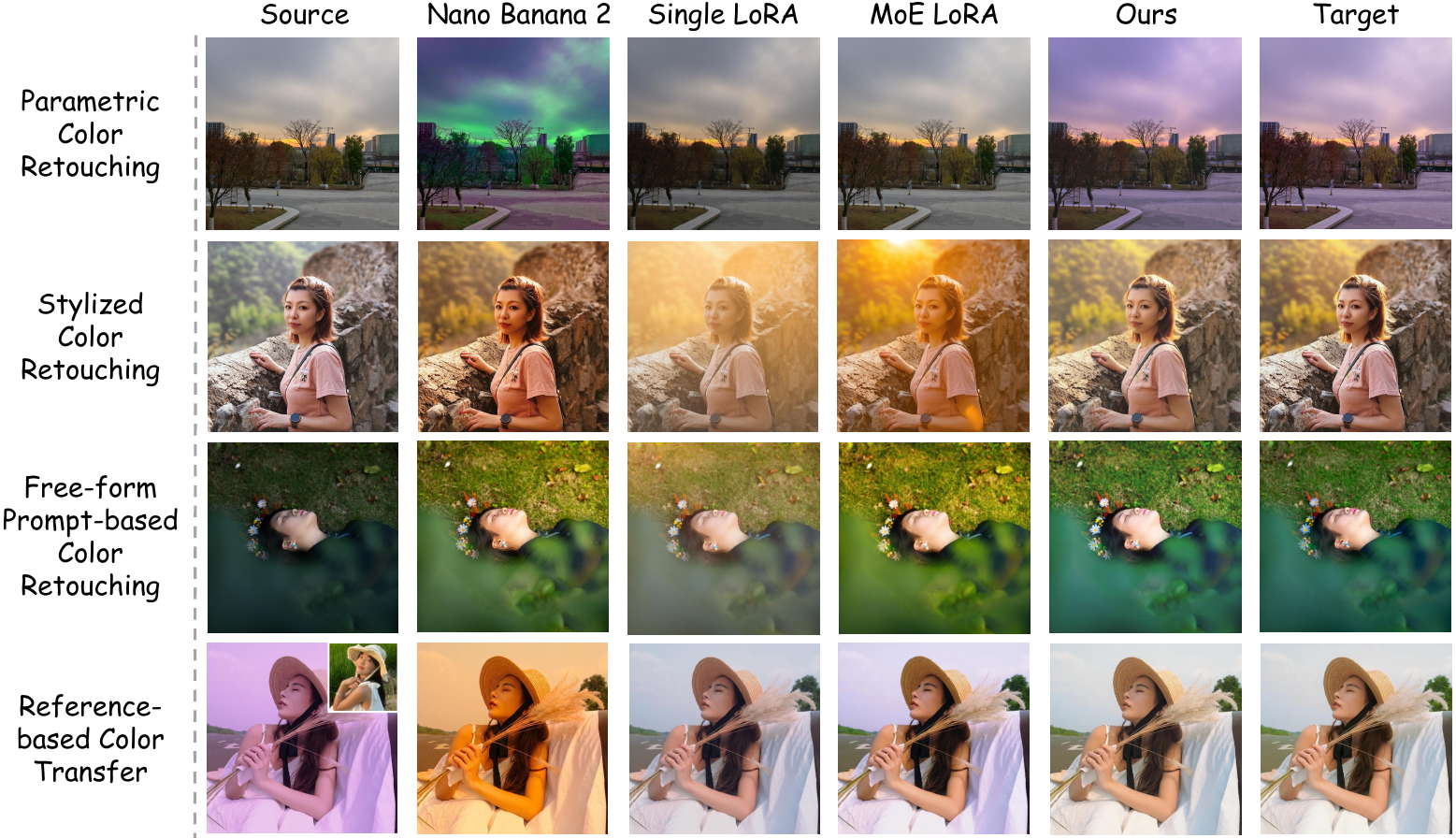}

    \captionsetup{hypcap=false}
    \captionof{figure}{
    Overview of \textbf{UniColorEdit} across two tasks: instruction-based color retouching (parametric, stylized, and free-form prompt-based) and reference-based color transfer. We compare our method with Nano Banana 2, single Low-Rank Adaptation (single-LoRA), and Mixture-of-Experts Low-Rank Adaptation (MoE-LoRA). UniColorEdit achieves precise instruction-guided color adjustments and faithful reference-based color transfer while preserving source image structure and semantic content.
    }

    \label{fig:introduce}
    \captionsetup{hypcap=true}
\end{strip}

\input{sec/0_abstract}    
\input{sec/1_intro}
\input{sec/2_related_work}

\input{sec/3_method}

\begin{table*}[t]
\centering
\caption{Ablation study of the unified architecture. Task-specific baselines are trained separately on their own subsets of UniColor-300K; unified variants are trained jointly on the full dataset. All models are evaluated on UniColorEval-2K (1K samples per task). $r$ is the rank of a single LoRA module, $E$ the number of MoE experts, and $r_{\mathrm{sh}}$ / $r_q$ the ranks of the shared and task-specific LoRA experts. Within each task and section, the best and second-best results are shown in \textcolor{red}{\textbf{red}} and \textcolor{blue}{blue}, respectively.}
\label{tab:ablation_unified}

\scriptsize
\renewcommand{\arraystretch}{1.15}
\setlength{\tabcolsep}{2pt}

\resizebox{\textwidth}{!}{%
\begin{tabular}{@{}l*{10}{c}@{}}

\toprule

& \multicolumn{5}{c}{
\textbf{Instruction-based Color Retouching}
}
& \multicolumn{5}{c}{
\textbf{Reference-based Color Transfer}
} \\

\cmidrule(lr){2-6}
\cmidrule(l){7-11}

\textbf{Model Variant}
& \textbf{SSIM}$\uparrow$
& \textbf{MSE}$\downarrow$
& \textbf{MSSWD}$\downarrow$
& \textbf{LPIPS}$\downarrow$
& \textbf{FID}$\downarrow$
& \textbf{SSIM}$\uparrow$
& \textbf{MSE}$\downarrow$
& \textbf{MSSWD}$\downarrow$
& \textbf{LPIPS}$\downarrow$
& \textbf{FID}$\downarrow$ \\

\midrule


\multicolumn{11}{c}{
\textit{Task-specific Baselines}
} \\

\midrule

Qwen-Image Backbone ($r=128$)
& 0.7104
& \second{0.0159}
& \second{4.6908}
& \second{0.3933}
& 18.2715
& 0.5411
& 0.03056
& \best{6.3935}
& 0.3953
& 25.2305 \\

FLUX.1 Kontext + CLIP + T5 ($r=128$)
& \second{0.7693}
& \best{0.0142}
& \best{4.5037}
& 0.3964
& \best{15.2349}
& \second{0.8710}
& \second{0.0121}
& 7.3674
& \second{0.1877}
& \second{14.4939} \\

FLUX.1 Kontext + VLM + Connector ($r=128$)
& \best{0.8441}
& 0.0166
& 5.3299
& \best{0.1672}
& \second{18.1743}
& \best{0.9002}
& \best{0.0085}
& \second{6.5979}
& \best{0.1181}
& \best{12.5070} \\

\midrule


\multicolumn{11}{c}{
\textit{Unified Architecture Ablations}
} \\

\midrule

+ Single-LoRA ($r=128$)
& 0.7891
& 0.0246
& 7.1111
& 0.2417
& 23.5784
& 0.8688
& 0.01518
& 8.4060
& 0.1694
& 18.3793 \\

+ MoE-LoRA ($E=4,\ r=32$)
& \best{0.8481}
& 0.0144
& 5.0839
& 0.1699
& \second{18.0156}
& 0.8777
& 0.0129
& 7.9295
& 0.1416
& 16.4320 \\

+ TRE-LoRA ($r_{\mathrm{sh}}=64,\ r_q=32$)
& 0.8021
& 0.0197
& 6.0651
& 0.1914
& 20.4261
& 0.8958
& 0.00934
& 6.8700
& 0.1195
& 13.2315 \\

+ MoE-LoRA + Disp.
($E=4,\ r=32$)
& 0.8286
& 0.0194
& 7.1390
& 0.2034
& 21.1734
& 0.8900
& 0.00988
& 7.2021
& 0.1248
& 13.6852 \\

+ TRE-LoRA + Disp.
($r_{\mathrm{sh}}=64,\ r_q=32$)
& 0.8304
& \second{0.0120}
& \second{4.3860}
& \second{0.1658}
& 20.2580
& \second{0.9097}
& \second{0.00469}
& \second{6.4480}
& \second{0.0885}
& \second{10.8540} \\

+ TRE-LoRA + Disp.
+ Color GRPO
($r_{\mathrm{sh}}=64,\ r_q=32$)
& \second{0.8462}
& \best{0.0110}
& \best{4.0680}
& \best{0.1434}
& \best{16.0860}
& \best{0.9142}
& \best{0.00404}
& \best{6.1920}
& \best{0.0815}
& \best{10.0980} \\

\bottomrule

\end{tabular}%
}
\end{table*}

\input{sec/4_exp}

\input{sec/5_conclusion}
\section*{LLM Usage Statement}

OpenAI ChatGPT was used for language polishing, while Anthropic Claude and DeepSeek assisted with pseudocode generation. All AI-assisted content was reviewed and verified by the authors, who take full responsibility for the manuscript.

{
    \small
    \bibliographystyle{ieeenat_fullname}
    \bibliography{UniColorEdit_CVPR}
}


\end{document}

%% file: sec/0_abstract.tex
\begin{abstract}
Photographic color grading plays a crucial role in visual aesthetics and stylistic expression, yet achieving professional-quality results requires substantial editing expertise. Recent diffusion models have made color editing more accessible through instruction-based color retouching and reference-based color transfer. However, these tasks are typically addressed separately, while naive joint training may introduce cross-task interference. To address these challenges, we propose \textbf{UniColorEdit}, a unified image editing framework built on a shared diffusion transformer (DiT) for both tasks. Specifically, we introduce \textbf{Task-Routed Experts (TRE)}, combining shared expert to learn transferable color priors with task-specific experts to capture distinct editing behaviors, enabling cross-task knowledge sharing while mitigating interference during supervised fine-tuning (SFT). Furthermore, we propose a color-aware extension of Group Relative Policy Optimization (GRPO), termed Color-GRPO, which constructs controlled color contrasts in a calibrated latent color subspace and assigns separate advantage estimates to color-related and residual directions. This enables targeted color optimization, improving color fidelity and perceptual quality while enhancing alignment with human preferences. We also construct \textbf{UniColor-300K}, a large-scale training dataset, and introduce \textbf{UniColorEval-2K}, a benchmark covering both tasks. Extensive experiments demonstrate that UniColorEdit achieves state-of-the-art overall performance across instruction-based color retouching and reference-based color transfer. Both datasets will be publicly released to facilitate future research.
\end{abstract}

\begin{figure*}[t]
    \centering
    \includegraphics[width=\textwidth]{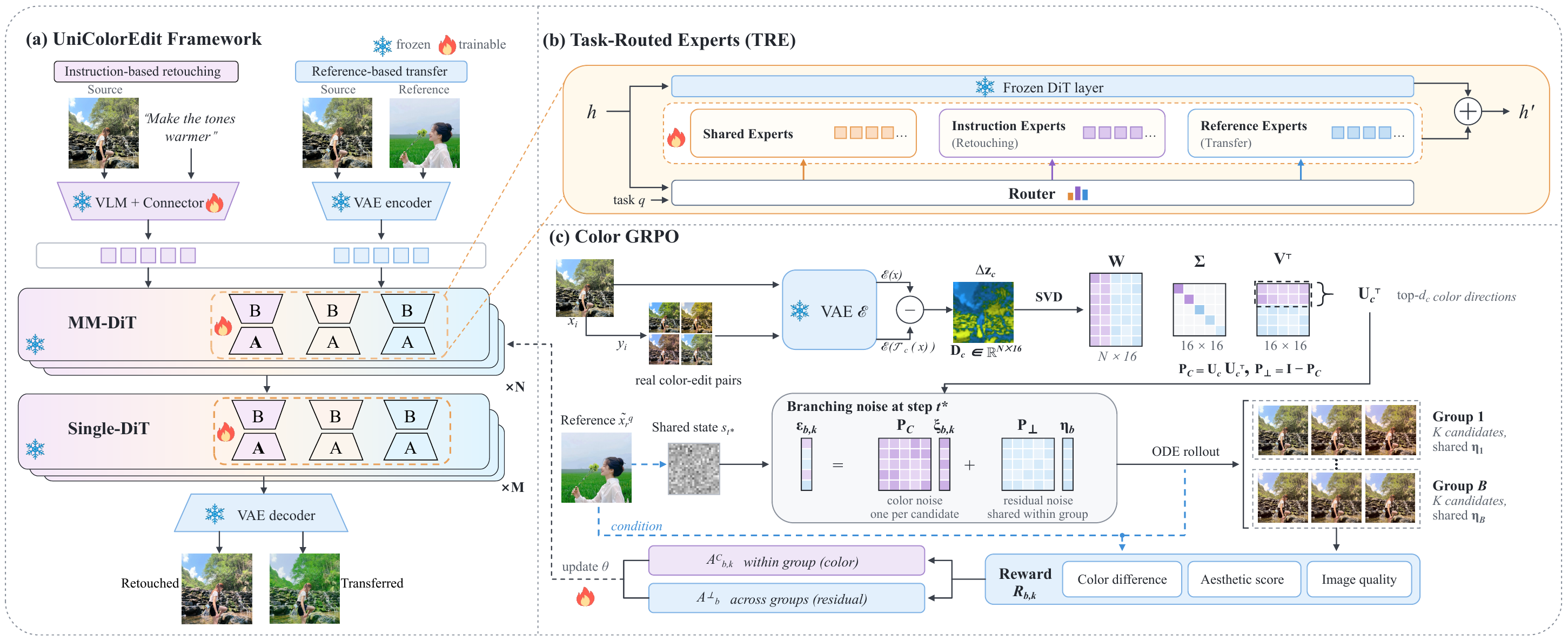}
    \caption{
    Overview of UniColorEdit. (a) Unified framework for two color editing tasks with multimodal conditioning and a shared DiT backbone. (b) Task-Routed Experts (TRE), enabling cross-task knowledge sharing and task specialization. (c) Color GRPO, featuring calibrated color subspace decomposition, controlled paired rollouts, and factorized optimization with multi-dimensional rewards and two-level leave-one-out advantages.
    }
\label{fig:model_structure}
\end{figure*}

%% file: sec/1_intro.tex
\section{Introduction}
\label{sec:intro}

Recent advances in smartphone imaging have made high-quality photography increasingly accessible. However, achieving desirable color tones and visual aesthetics still requires considerable post-processing expertise. Conventional tools such as Adobe Lightroom and Photoshop offer powerful editing capabilities but involve complex manual operations. Recent large-scale image editing models have simplified this process through natural language instructions, making professional-quality photo editing more accessible.

Existing color editing methods mainly focus on two tasks: \emph{instruction-based color retouching} and \emph{reference-based color transfer}. Specialized approaches typically address only one task, such as JarvisEvo~\cite{lin2025jarvisevo} and ModFlows~\cite{larchenko2025color}. General-purpose editing models, such as Nano Banana 2~\cite{google2026nanobanana2}, support diverse editing instructions but may struggle with precise color control. As illustrated in Fig.~\ref{fig:introduce}, directly applying single Low-Rank Adaptation (single-LoRA)~\cite{hu2022lora} or Mixture-of-Experts Low-Rank Adaptation (MoE-LoRA)~\cite{wu2024mole} to a shared backbone also fails to achieve consistent and accurate color transformations across both tasks. In contrast, our UniColorEdit produces more faithful color results while better preserving source image structure and semantic content, demonstrating the potential of unified learning with task-specific specialization.

To address these challenges, we propose \textbf{UniColorEdit}, a unified diffusion transformer (DiT) framework for instruction-based color retouching and reference-based color transfer, as illustrated in Fig.~\ref{fig:model_structure}. We introduce \textbf{Task-Routed Experts (TRE)}, which combines shared and task-specific experts for cross-task knowledge sharing while mitigating task interference during supervised fine-tuning (SFT). Furthermore, we propose a color-aware extension of Group Relative Policy Optimization (GRPO)~\cite{shao2024deepseekmath}, termed \textbf{Color GRPO}, which performs targeted policy optimization by separating color-related and residual variations in a calibrated latent color subspace, leveraging existing perceptual, aesthetic, and color fidelity signals without additional reward model training.

Our main contributions are summarized as follows:
\begin{itemize}
    \item \textbf{Unified Color Editing Architecture.}
    We propose UniColorEdit, a unified diffusion transformer framework with TRE-LoRA, enabling knowledge sharing and task specialization across instruction-based color retouching and reference-based color transfer.

    \item \textbf{Color-Aware Policy Optimization.}
    We introduce Color GRPO, which employs calibrated color subspace sampling and factorized advantage estimation to enable targeted color optimization without additional reward model training.

    \item \textbf{Datasets and State-of-the-Art Performance.}
    We construct UniColor-300K for unified supervised fine-tuning and UniColorEval-2K for evaluating both color editing tasks. Extensive experiments demonstrate that UniColorEdit achieves state-of-the-art overall performance across instruction-based color retouching and reference-based color transfer.
\end{itemize}

%% file: sec/2_related_work.tex
\section{Related Work}

\subsection{Instruction-Based Color Retouching}
Color retouching adjusts chromatic attributes while preserving image content and photorealism. Early approaches relied on hand-crafted transformations~\cite{pitie2007automated}, followed by learning-based enhancement methods~\cite{moran2020deeplpf}. Recent diffusion models and MLLM-driven agents further improve instruction understanding and editing capabilities~\cite{wu2026retouchiq,lin2025jarvisart,lin2025jarvisevo}. However, existing methods often struggle with fine-grained color control and content preservation. General-purpose editors, such as FLUX.1 Kontext and Qwen-Image-Edit, provide flexible instruction following but lack specialized optimization for professional color editing~\cite{blackforestlabs2025fluxkontext,wu2025qwenimage}.

\subsection{Reference-Based Color Transfer}
Classical methods transfer global color statistics but lack semantic awareness and fine-grained correspondence~\cite{pitie2005ndimensional}. Learning-based enhancement methods provide adaptive color transformations~\cite{ma2026acetone,gong2025salut}, while reference-guided editing introduces external image conditioning~\cite{brooks2023instructpix2pix,ye2023ipadapter,lin2024ctrlx}. Recent approaches, including ModFlows, explicitly model source-to-reference color distribution mappings~\cite{larchenko2025color}. Nevertheless, existing methods may introduce unintended changes to texture, appearance, or spatial structure, particularly for unaligned image pairs~\cite{yan2026reference,liu2025manganinja}. Semantic-aware style transfer improves cross-image correspondence but often entangles color with texture and material~\cite{he2026stylegallery,shang2025scsa}. In contrast, color transfer should treat the reference as a source of \emph{color authority}, rather than \emph{spatial authority}, preserving the source structure and semantic content.

\subsection{Preference-Aligned Reinforcement Learning}
Recent preference-based reward models, including PickScore and ImageReward, provide human-aligned signals for visual generation~\cite{kirstain2023pickapic,xu2023imagereward}, while RALI, LAION Aesthetic Predictor, and UniPercept assess perceptual quality and aesthetics~\cite{zhao2026rali,laion2022aesthetic,cao2025unipercept}. Meanwhile, GRPO-based methods explore preference optimization for visual generation~\cite{liu2025flowgrpo,yu2025smartgrpo,deng2026densegrpo}. However, these approaches typically optimize image-level rewards, making color improvements difficult to disentangle from changes in structure, texture, and overall appearance. This motivates color-aware optimization that explicitly separates color-related improvements from other visual changes.

%% file: sec/3_method.tex
\begin{figure*}[!t]
    \centering
    \includegraphics[width=\textwidth]
    {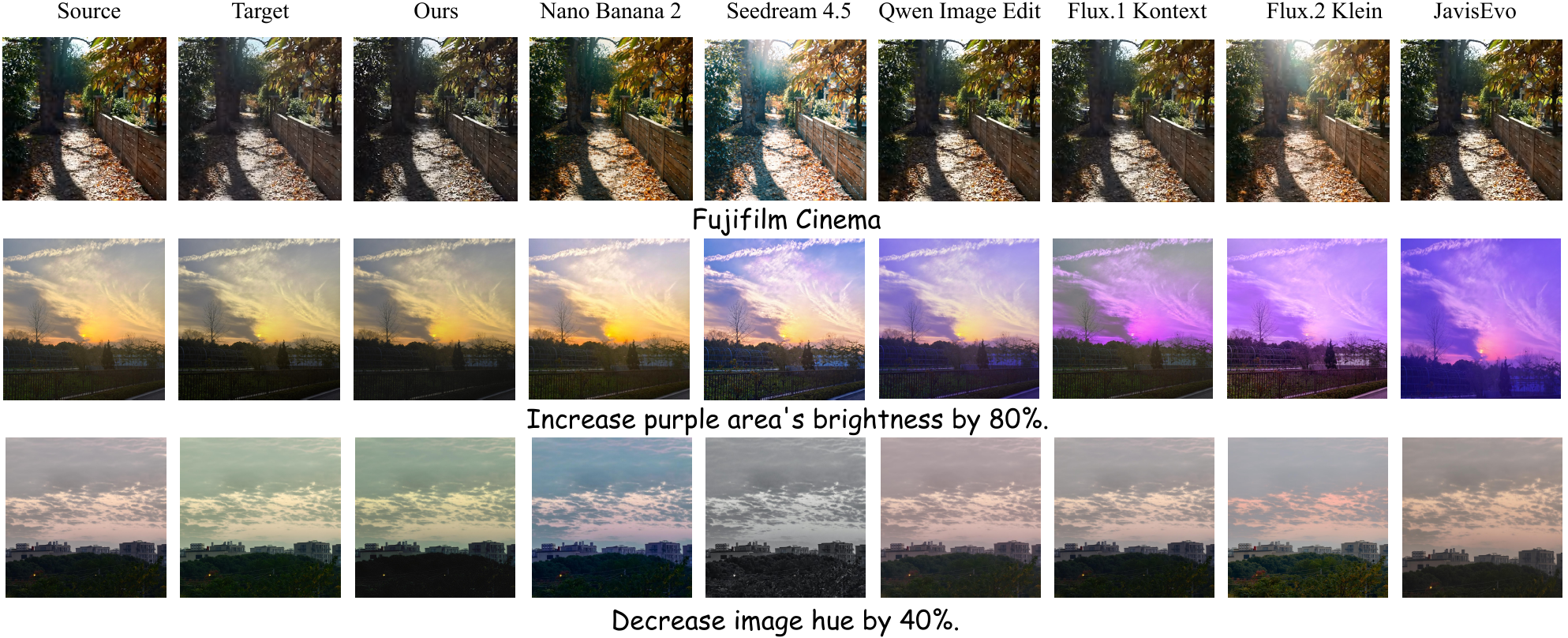}
    \caption{
    Qualitative comparison with state-of-the-art methods on instruction-based color retouching. UniColorEdit effectively follows both global and region-specific color instructions while preserving source content and fine-grained details, producing more consistent color adjustments with fewer unintended modifications.
    }
    \label{fig:retouch}
\end{figure*}

\section{Method}

\subsection{Overview}
\label{sec:overview}

Given a source image $x$, an editing instruction $t$, and an optional reference image $x_r$, UniColorEdit performs either instruction-based color retouching or reference-based color transfer, indexed by $q\in\{\mathrm{retouch},\mathrm{transfer}\}$:
\begin{equation}
\begin{split}
\tilde{x}_r^{\,q}
&=
\begin{cases}
\varnothing, & q=\mathrm{retouch},\\
x_r, & q=\mathrm{transfer},
\end{cases}\\[-1mm]
\hat{y}
&=
G_{\theta}\!\left(
\mathcal{C}_{\psi}(x,t,\tilde{x}_r^{\,q},q)
\right).
\end{split}
\label{eq:unified_framework}
\end{equation}
where $\hat{y}$ denotes the edited image, $\tilde{x}_r^{\,q}$ represents the task-dependent reference input, and $\varnothing$ indicates the absence of a reference image. $\mathcal{C}_{\psi}$ is the multimodal conditioning module with trainable parameters $\psi$, and $G_{\theta}$ denotes the shared FLUX.1-Kontext diffusion transformer backbone with adaptation parameters $\theta$.

\subsection{Unified Color Editing with Task-Routed Experts}
\label{sec:tre}

As illustrated in Fig.~\ref{fig:model_structure},
the multimodal conditioning module
$\mathcal{C}_{\psi}$ employs
Qwen2.5-VL~\cite{bai2025qwen2p5vl} to extract
task-aware visual and textual representations.
A trainable Connector projects these representations into the DiT
conditioning space. Meanwhile, the source and
optional reference images are encoded into VAE
latents, with a null reference latent used for
retouching. The resulting multimodal conditions
are incorporated into the shared FLUX.1-Kontext
backbone equipped with TRE-LoRA.

\paragraph{Task-Routed Experts.}
TRE decomposes LoRA adaptation into one shared expert and two task-specific experts. The shared expert captures transferable color representations, while task-specific experts specialize in instruction-based retouching and reference-based transfer. Unlike conventional MoE architectures with learned gating, TRE adopts deterministic routing based on the task identifier $q\in\{\mathrm{retouch},\mathrm{transfer}\}$, activating only the shared expert and the corresponding task-specific expert. Following LoRA~\cite{hu2022lora}, the effective weight is:
\begin{equation}
W_{\mathrm{eff}}^{(q)}
=
W_0
+
\frac{\alpha_{\mathrm{sh}}}{r_{\mathrm{sh}}}
B_{\mathrm{sh}}A_{\mathrm{sh}}
+
\frac{\alpha_q}{r_q}B_qA_q,
\label{eq:tre_weight}
\end{equation}
where $W_0$ denotes the frozen pretrained weight; the subscripts $\mathrm{sh}$ and $q$ indicate the shared and task-specific experts, respectively; and $\alpha$ and $r$ denote their corresponding scaling factors and ranks. This design enables shared color knowledge and task-specific adaptation.

\paragraph{Auxiliary Dispersive Regularization and SFT Objective.}
Following the task-aware contrastive learning
strategy of X2Edit~\cite{ma2026x2edit}, we further
incorporate an operation-aware dispersive
regularization term for retouching, covering
12 parametric color adjustments and 12 stylized
color editing operations. Samples with the same
operation label are treated as positives, while
those with different labels serve as negatives.
Given normalized intermediate features
$\bar{\mathbf{h}}_i$, the regularization loss is
defined as
\begin{equation}
\mathcal{L}_{\mathrm{disp}}
=
-\frac{1}{|\mathcal{I}_+|}
\sum_{i\in\mathcal{I}_+}
\log
\frac{
\sum_{j=1}^{N}
M_{ij}\exp(-D_{ij}/\tau)
}{
\sum_{k=1}^{N}
\exp(-D_{ik}/\tau)
},
\label{eq:disp_loss}
\end{equation}
where
$D_{ij}=\|\bar{\mathbf{h}}_i-\bar{\mathbf{h}}_j\|_2^2$
is the squared feature distance,
$M_{ij}=\mathbb{I}(o_i=o_j,\ i\neq j)$
indicates positive pairs,
$\tau$ is the temperature parameter, and
$\mathcal{I}_+=\{i:\sum_j M_{ij}>0\}$
denotes the set of valid anchors.
This regularization encourages operation-aware
feature discrimination.

The overall supervised fine-tuning objective is
\begin{equation}
\begin{aligned}
\mathcal{L}_{\mathrm{sup}}
={}&
\mathbb{E}_{\mathcal{D}_{\mathrm{retouch}}}
\left[
\mathcal{L}_{\mathrm{fm}}^{\mathrm{retouch}}
+
\lambda_{\mathrm{disp}}\mathcal{L}_{\mathrm{disp}}
\right]\\
&+
\mathbb{E}_{\mathcal{D}_{\mathrm{transfer}}}
\left[
\mathcal{L}_{\mathrm{fm}}^{\mathrm{transfer}}
\right],
\end{aligned}
\label{eq:supervised_objective}
\end{equation}
where $\mathcal{D}_{\mathrm{retouch}}$ and
$\mathcal{D}_{\mathrm{transfer}}$ denote the
corresponding training datasets,
$\mathcal{L}_{\mathrm{fm}}$ is the flow-matching
loss, and $\lambda_{\mathrm{disp}}$ controls
the regularization strength.

\subsection{Color GRPO Optimization}
\label{sec:grpo}

Standard GRPO independently samples candidates, making color variations entangled with structural and textural changes and hindering color-specific credit assignment. We propose \textbf{Color GRPO}, which combines calibrated color subspace sampling with controlled rollouts for factorized optimization. Candidate rewards combine perceptual quality from RALI~\cite{zhao2026rali}, visual aesthetics from the LAION Aesthetic Predictor~\cite{laion2022aesthetic}, and color fidelity via SWD~\cite{Heitz_2021_CVPR} as
\begin{equation}
\begin{aligned}
R(\hat y,y,\tilde x_r^{\,q})={}&
w_q\,\mathrm{RALI}(\hat y)
+w_a\,\mathrm{Aesthetic}(\hat y)\\
&+w_c\,\mathrm{ColorFid}(\hat y,y,\tilde x_r^{\,q}),
\end{aligned}
\label{eq:reward_combo}
\end{equation}
with $w_q+w_a+w_c=1$ (task-specific weights in the supplementary material).

To identify color-sensitive directions in the VAE latent space, we calibrate against real color-edit pairs $\mathcal{X}_{\mathrm{cal}}=\{(x_i,y_i)\}_{i=1}^{M}$ from the same source$\to$target distribution used for RL training, and compute
\begin{equation}
\Delta\mathbf{z}_{c,i}
=
\mathcal{E}_{\mathrm{VAE}}(y_i)-\mathcal{E}_{\mathrm{VAE}}(x_i).
\label{eq:color_latent_diff}
\end{equation}
Pooled per-location differences form $\mathbf{D}_{c}\in\mathbb{R}^{N\times16}$, and SVD gives
\begin{equation}
\mathbf{D}_{c}=\mathbf{W}\boldsymbol{\Sigma}\mathbf{V}^{\top},
\qquad
\mathbf{U}_{c}=\mathbf{V}_{[:,1:d_c]},
\label{eq:color_subspace}
\end{equation}
where $\mathbf{U}_{c}\in\mathbb{R}^{16\times d_c}$ defines the calibrated color subspace, with $\mathbf{P}_{C}=\mathbf{U}_{c}\mathbf{U}_{c}^{\top}$, $\mathbf{P}_{\perp}=\mathbf{I}-\mathbf{P}_{C}$.

At a selected branching timestep $t^{*}$, we construct $B$ residual groups with $K$ candidates each ($B,K\geq2$), sharing $\boldsymbol{\eta}_b$ within group $b$ but independently sampling $\boldsymbol{\xi}_{b,k}$:
\begin{equation}
\boldsymbol{\epsilon}_{b,k}
=
\mathbf{P}_{C}\boldsymbol{\xi}_{b,k}
+
\mathbf{P}_{\perp}\boldsymbol{\eta}_{b}.
\label{eq:cc_noise}
\end{equation}
Thus $\mathbf{P}_{\perp}(\boldsymbol{\epsilon}_{b,k}-\boldsymbol{\epsilon}_{b,k'})=\mathbf{0}$ for $k\neq k'$: within-group differences lie purely in the color subspace. The $G=BK$ candidates share the pre-branching trajectory, remain conditioned on the source image $x$, and follow deterministic ODE updates thereafter.

Given rewards $R_{b,k}$ and group means $\bar{R}_b=\frac{1}{K}\sum_{k}R_{b,k}$, two-level leave-one-out gives
\begin{equation}
\begin{aligned}
A^{C}_{b,k}
&=R_{b,k}
-\frac{1}{K-1}\sum_{k'\neq k}R_{b,k'},\\
A^{\perp}_{b}
&=\bar{R}_{b}
-\frac{1}{B-1}\sum_{b'\neq b}\bar{R}_{b'}.
\end{aligned}
\label{eq:cc_adv}
\end{equation}

At the branching step, the transition is isotropic Gaussian with mean $\boldsymbol{\mu}_{\theta}(s)$, variance $\sigma_t^2\mathbf{I}$, so
\begin{equation}
\|\mathbf{a}-\boldsymbol{\mu}_{\theta}(s)\|_2^2
=\|\mathbf{P}_{C}(\mathbf{a}-\boldsymbol{\mu}_{\theta}(s))\|_2^2
+\|\mathbf{P}_{\perp}(\mathbf{a}-\boldsymbol{\mu}_{\theta}(s))\|_2^2,
\label{eq:logprob_split}
\end{equation}
giving a factorized importance ratio $\rho_{b,k}=\rho^{C}_{b,k}\rho^{\perp}_{b}$ (derivation and FP32 numerical check, relative error $3\times10^{-9}$, in the supplementary material). The Color GRPO objective is

\begin{equation}
\begin{aligned}
\mathcal{L}_{\mathrm{ColorGRPO}}(\theta)
={}&-\mathbb{E}_{\mathcal{D},\mathcal{P}_{\mathrm{Color}}}
\Bigg[
\frac{1}{BK}\sum_{b,k}
\Big[
\\
&+\ell_{\mathrm{clip}}(\rho^C_{b,k},A^C_{b,k})
\\
&+\ell_{\mathrm{clip}}(\rho^\perp_b,A^\perp_b)
\Big]
\\
&-\beta D_{\mathrm{KL}}
\bigl(
\pi_\theta(\cdot|s)
\,\|\,
\pi_{\mathrm{ref}}(\cdot|s)
\bigr)
\Bigg].
\end{aligned}
\label{eq:color_grpo}
\end{equation}

\begin{equation}
\ell_{\mathrm{clip}}(\rho,A)
=\min\{\rho A,\,\operatorname{clip}(\rho,1-\varepsilon,1+\varepsilon)A\}.
\label{eq:color_grpo_clip}
\end{equation}
Here $(x,y,\tau,\tilde{x}_r^{\,q},q)\sim\mathcal{D}$ follows Eq.~\ref{eq:unified_framework}, and $\mathcal{P}_{\mathrm{Color}}$ is the branching-noise distribution of Eq.~\ref{eq:cc_noise}. $\pi_{\mathrm{old}}$ is fixed for one rollout while $\theta$ is updated across the $T$ denoising steps (optionally $n_{\mathrm{epoch}}$ passes), which is what makes $\rho_{b,k}\neq1$ meaningful. Algorithm~\ref{alg:color_grpo} summarizes the full procedure.

\begin{algorithm}[t]
\caption{Color GRPO Optimization}
\label{alg:color_grpo}
\small
\begin{algorithmic}[1]
\STATE \textbf{Inputs:} $\mathcal{X}_{\mathrm{cal}}$; $\mathcal{D}$; $\pi_\theta$; $\pi_{\mathrm{ref}}$; $d_c$; $B,K\,(\geq2)$; $t^*$; $T$; $\varepsilon$; $\beta$; $n_{\mathrm{epoch}}$.
\STATE $\mathbf{D}_c \gets \operatorname{ColorDiff}(\mathcal{X}_{\mathrm{cal}})$; $\mathbf{U}_c \gets \operatorname{TopSVD}(\mathbf{D}_c,d_c)$ \hfill (Eq.\ref{eq:color_latent_diff}--\ref{eq:color_subspace})
\STATE $\mathbf{P}_C \gets \mathbf{U}_c\mathbf{U}_c^\top$; $\mathbf{P}_\perp \gets \mathbf{I}-\mathbf{P}_C$
\FOR{each training iteration}
    \STATE $\pi_{\mathrm{old}}\gets\pi_\theta$; sample $(x,y,\tau,\tilde{x}_r^{\,q},q)\sim\mathcal{D}$
    \STATE Run $\pi_{\mathrm{old}}(\cdot\mid x,\tau,\tilde x_r^{\,q},q)$ to step $t^*$, obtaining $s_{t^*}$
    \STATE Sample $\eta_b\sim\mathcal N(0,I)$ for $b{=}1{:}B$; $\xi_{b,k}\sim\mathcal N(0,I)$ for $b{=}1{:}B,k{=}1{:}K$
    \STATE $\epsilon_{b,k}\gets P_C\xi_{b,k}+P_\perp\eta_b$ \hfill (Eq.\ref{eq:cc_noise})
    \STATE $(\hat y_{b,k},a_{b,k})\gets\operatorname{Rollout}(s_{t^*},\epsilon_{b,k},x,\tau,\tilde x_r^{\,q},q)$
    \STATE $R_{b,k}\gets R(\hat y_{b,k},y,\tilde x_r^{\,q})$ \hfill (Eq.\ref{eq:reward_combo})
    \STATE $\bar R_b\gets\frac1K\sum_k R_{b,k}$; $(A^C,A^\perp)\gets\operatorname{TwoLevelLOO}(R,\bar R)$ \hfill (Eq.\ref{eq:cc_adv})
    \FOR{$e=1$ to $n_{\mathrm{epoch}}$, $j=1$ to $T$}
        \STATE Update $\theta$ minimizing $\mathcal{L}_{\mathrm{ColorGRPO}}$ at step $j$ with fixed $\pi_{\mathrm{old}},\pi_{\mathrm{ref}},\varepsilon,\beta$ \hfill (Eq.\ref{eq:color_grpo})
    \ENDFOR
\ENDFOR
\STATE \textbf{Return} $\pi_\theta$
\end{algorithmic}
\end{algorithm}

\begin{table*}[t]
\centering

\caption{Quantitative comparison on instruction-based color retouching and reference-based color transfer. Methods are grouped into general editing models, task-specific color editing models, and reinforcement learning methods. For each task and metric, the best and second-best results are shown in \textcolor{red}{\textbf{red}} and \textcolor{blue}{blue}, respectively. $^{*}$ denotes models fine-tuned on the corresponding task-specific datasets.}
\label{tab:main_results}

\small
\renewcommand{\arraystretch}{1.15}
\setlength{\tabcolsep}{2pt}

\begin{tabular*}{\textwidth}{
@{\extracolsep{\fill}}
llcccccc
@{}
}

\toprule

\textbf{Type}
& \textbf{Method}
& \textbf{SSIM}$\uparrow$
& \textbf{LPIPS}$\downarrow$
& \textbf{PSNR}$\uparrow$
& \textbf{MSSWD}$\downarrow$
& \textbf{\boldmath$\Delta E_{00}\downarrow$}
& \textbf{FID}$\downarrow$ \\

\midrule


\multicolumn{8}{c}{
\textbf{Instruction-Based Color Retouching}
} \\

\midrule


\multirow{7}{*}{General Editing Model}
& Nano Banana 2~\cite{google2026nanobanana2}
& 0.7909 & 0.1864 & 20.9513 & 5.1592 & 10.1596 & 20.5808 \\

& Seedream 4.5~\cite{chen2025seedream}
& 0.5909 & 0.3125 & 16.1041 & 7.1999 & 14.3238 & 33.1513 \\

& Qwen Image Edit \cite{wu2025qwenimage}
& 0.5428 & 0.6318 & 12.9138 & 6.3213 & 18.9920 & 39.7109 \\

& Qwen Image Edit$^{*}$ \cite{wu2025qwenimage}
& 0.7104 & 0.3933 & 20.4936 & 4.6908 & 9.4318 & 18.2715 \\

& FLUX.1 Kontext \cite{blackforestlabs2025fluxkontext}
& 0.7133 & 0.4398 & 19.8462 & 6.6419 & 12.0351 & 20.4605 \\

& FLUX.1 Kontext$^{*}$ \cite{blackforestlabs2025fluxkontext}
& 0.7693 & 0.3964 & \second{22.0522}
& 4.5037 & 8.6726 & \best{15.2349} \\

& FLUX.2 Klein \cite{flux-2-2025}
& 0.6666 & 0.5054 & 15.4935 & 10.3057 & 17.6238 & 34.9439 \\

\midrule


\multirow{2}{*}{Color Retouching Model}
& JarvisEvo \cite{lin2025jarvisevo}
& 0.7841 & 0.2433 & 21.5285 & 4.9833 & 10.5201 & 19.4063 \\

& UniColorEdit
& 0.8304 & 0.1658 & 21.8190
& \second{4.3860} & \second{8.4980} & 20.2580 \\

\midrule


\multirow{2}{*}{Reinforcement Learning Model}
& UniColorEdit w/ Flow GRPO \cite{liu2025flowgrpo}
& \second{0.8305} & \second{0.1656} & 21.7805
& 4.4351 & 8.5729 & 20.2786 \\

& UniColorEdit w/ Color GRPO
& \best{0.8462} & \best{0.1434} & \best{22.6120}
& \best{4.0680} & \best{7.8785} & \second{16.0860} \\

\midrule


\multicolumn{8}{c}{
\textbf{Reference-Based Color Transfer}
} \\

\midrule

\textbf{Type}
& \textbf{Method}
& \textbf{SSIM}$\uparrow$
& \textbf{LPIPS}$\downarrow$
& \textbf{PSNR}$\uparrow$
& \textbf{MSSWD}$\downarrow$
& \textbf{\boldmath$\Delta E_{00}\downarrow$}
& \textbf{FID}$\downarrow$ \\

\midrule


\multirow{5}{*}{General Editing Model}
& Nano Banana 2~\cite{google2026nanobanana2}
& 0.5496 & 0.4657 & 13.7312 & 8.3568 & 20.2082 & 41.7220 \\

& Seedream 4.5~\cite{chen2025seedream}
& 0.5748 & 0.4981 & 13.7045 & 8.2748 & 19.9826 & 43.3881 \\

& Qwen Image Edit$^{*}$ \cite{wu2025qwenimage}
& 0.5411 & 0.3953 & 16.4542 & 6.3935 & 11.8668 & 25.2305 \\

& FLUX.1 Kontext$^{*}$ \cite{blackforestlabs2025fluxkontext}
& 0.8710 & 0.1877 & 21.9189 & 7.3674 & 7.9788 & 14.4939 \\

& FLUX.2 Klein \cite{flux-2-2025}
& 0.6450 & 0.4639 & 15.0954 & 11.3542 & 18.5068 & 53.6107 \\

\midrule


\multirow{5}{*}{Color Transfer Model}
& ICTone \cite{deng2026tone}
& 0.9049 & 0.1367 & 22.4047 & 7.5732 & 7.6665 & 18.6183 \\

& ModFlows \cite{larchenko2025color}
& 0.8365 & 0.2563 & 19.4218
& \best{3.2605} & 10.7452 & 29.1298 \\

& ACETone \cite{ma2026acetone}
& 0.8821 & 0.1539 & 18.5218 & 10.0450 & 12.1848 & 20.5243 \\

& SA-LUT \cite{gong2025salut}
& 0.7678 & 0.2605 & 15.6718 & 10.0921 & 14.4135 & 32.8415 \\

& UniColorEdit
& \second{0.9097} & \second{0.0885} & \second{25.6960}
& 6.4480 & \second{5.2940} & 10.8540 \\

\midrule


\multirow{2}{*}{Reinforcement Learning Model}
& UniColorEdit w/ Flow GRPO \cite{liu2025flowgrpo}
& 0.9075 & 0.0899 & 25.3770
& 6.4291 & 5.4525 & \second{10.8526} \\

& UniColorEdit w/ Color GRPO
& \best{0.9142} & \best{0.0815} & \best{26.2560}
& \second{6.1920} & \best{5.0077} & \best{10.0980} \\

\bottomrule

\end{tabular*}
\end{table*}

\begin{figure*}[!t]
    \centering
    \includegraphics[width=\textwidth]
    {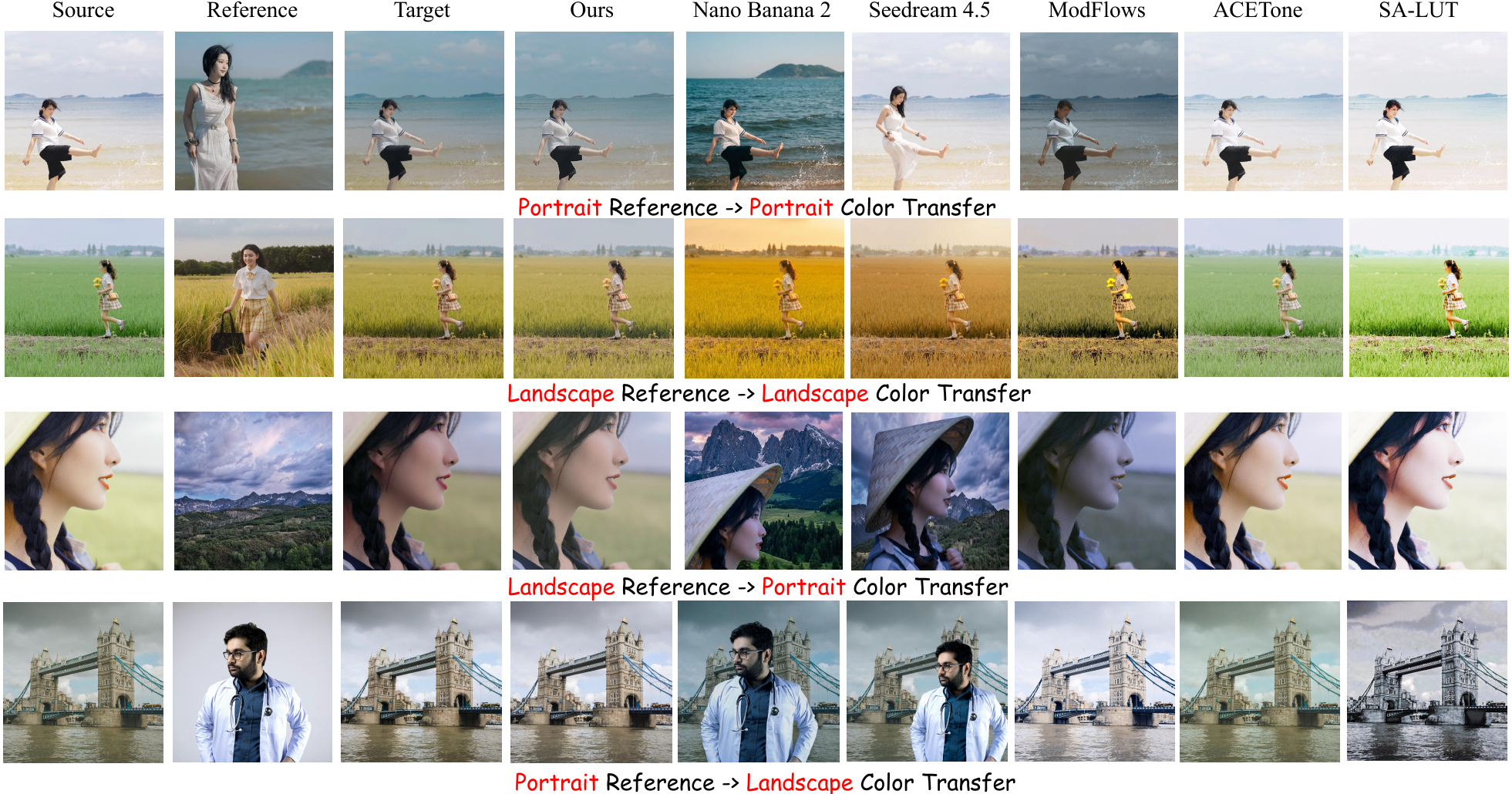}
    \caption{
    Qualitative comparison with state-of-the-art methods on reference-based color transfer. We evaluate four transfer scenarios involving portrait and landscape images, including both intra-domain and cross-domain color transfer. UniColorEdit effectively transfers reference color characteristics while preserving the source image's semantic content and spatial structure, reducing unwanted color shifts and visual artifacts.
    }
    \label{fig:transfer}
\end{figure*}

%% file: sec/4_exp.tex
\section{Experiments}

\paragraph{Implementation Details.}
We select FLUX.1 Kontext~\cite{blackforestlabs2025fluxkontext} over Qwen-Image~\cite{wu2025qwenimage} as our backbone. A lightweight connector is pretrained to replace  CLIP~\cite{radford2021learning} and T5~\cite{raffel2020exploring}  conditioning with Qwen2.5-VL features while freezing both pretrained models, then jointly fine-tuned with TRE-LoRA  on UniColor-300K. SFT runs for 10 epochs at $1024\times1024$ using AdamW~\cite{loshchilov2019adamw}, with LoRA/connector learning rates of $10^{-4}$/$10^{-5}$, shared/task-specific ranks of 64/32, and $\lambda_{\mathrm{disp}}=0.02$. Color GRPO trains on 10K samples per task for 20 epochs, with a learning rate of $5\times10^{-5}$, KL coefficient of 0.004, and clipping threshold of 0.01. All training uses BF16 on eight NVIDIA H20 GPUs.

\paragraph{Evaluation and Datasets.}
We evaluate instruction-based color retouching and reference-based color transfer using SSIM, LPIPS~\cite{zhang2018lpips} and PSNR for content preservation, MSSWD~\cite{he2024ms-swd} and $\Delta E_{00}$~\cite{sharma2005ciede2000} for color fidelity, and FID~\cite{heusel2017fid} for distributional similarity. Connector pretraining uses color-related samples from OmniEdit~\cite{wei2025omniedit}, MagicBrush~\cite{zhang2023magicbrush}, OmniConsistency~\cite{song2025omniconsistency}, AnyEdit~\cite{yu2025anyedit}, and ImgEdit~\cite{ye2025imgedit}, with ICEdit filtering~\cite{zhang2025icedit} and multi-turn examples excluded. UniColor-300K comprises 100K retouching samples from MMArt~\cite{lin2025jarvisart}, FilmSet~\cite{li2023filmset}, and Seedream4.5, plus 200K transfer triplets following ICTone~\cite{deng2026tone}. We introduce UniColorEval-2K with 1K samples per task, using source-disjoint splits for all evaluations and ablations.

\subsection{Main Results}
\paragraph{Quantitative Results.}
Table~\ref{tab:main_results} compares UniColorEdit with state-of-the-art methods on UniColorEval-2K. Overall, our method achieves consistently strong performance across both instruction-based color retouching and reference-based color transfer, outperforming general editing models and specialized baselines. In particular, superior SSIM and LPIPS indicate better structural preservation and perceptual consistency, while PSNR and $\Delta E_{00}$ reflect improved pixel-level fidelity and perceptual color accuracy. These results demonstrate that UniColorEdit achieves precise color transformations while preserving image content. Furthermore, compared with standard Flow GRPO, Color GRPO consistently improves all six metrics across both tasks, validating the effectiveness of color-aware policy optimization.

\paragraph{Qualitative Results.}
Figs.~\ref{fig:retouch} and~\ref{fig:transfer} present qualitative comparisons with state-of-the-art methods across both editing tasks. As shown in Fig.~\ref{fig:retouch}, UniColorEdit effectively handles global and region-specific color editing while preserving source content and fine-grained details with fewer unintended modifications. Competing methods often produce excessive color shifts, inconsistent tonal adjustments, or unintended changes to image content, particularly under fine-grained and complex instructions. In contrast, UniColorEdit achieves more controlled and natural color adjustments while preserving image structure and fine-grained details. Fig.~\ref{fig:transfer} further demonstrates its versatility across portrait and landscape transfer, including challenging cross-domain scenarios. Compared with existing methods, UniColorEdit more faithfully transfers reference colors while preserving source content and structure, with fewer visual artifacts.

\subsection{User Study}
\begin{figure}[t]
    \centering
    \includegraphics[width=\linewidth]{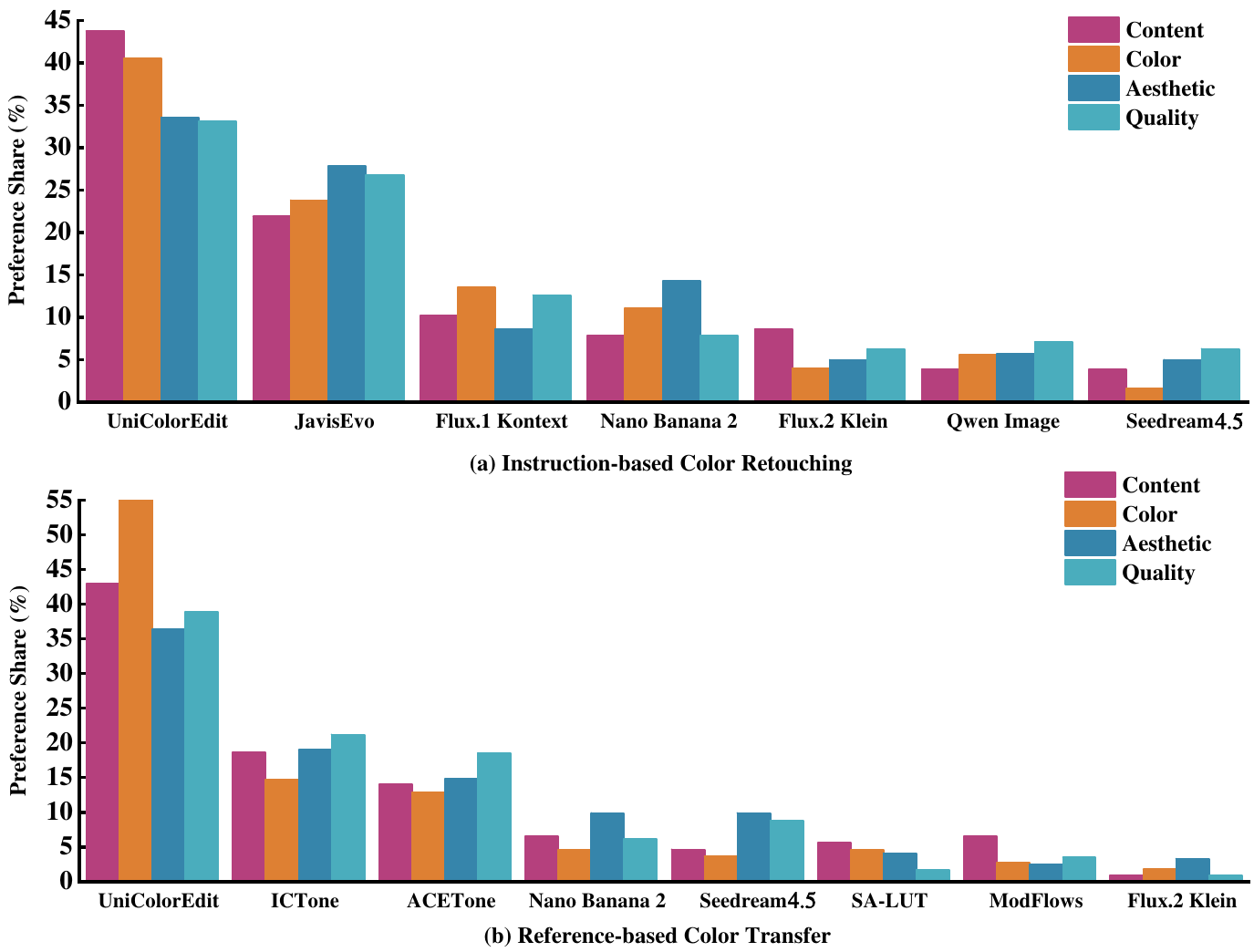}
    \caption{
        \textbf{Human preference evaluation.}
        Comparison of UniColorEdit with competing methods
        on (a) instruction-based color retouching and
        (b) reference-based color transfer.
        Preferences are evaluated across four dimensions:
        content consistency, color fidelity, aesthetic appeal,
        and image quality.
    }
    \label{fig:user_study}
\end{figure}

We conduct a user study with 35 participants on 20 instruction-based color retouching and 20 reference-based color transfer cases. Participants evaluate five randomly assigned cases per task, comparing our method against six retouching baselines and seven transfer baselines, with ground-truth (GT) images as references. Preferences are assessed across four dimensions: content consistency, color fidelity, aesthetic appeal, and image quality. As shown in Fig.~\ref{fig:user_study}, our method achieves the highest human preference across all dimensions in both tasks.

\begin{table}[t]
\centering

\caption{
Effect of Color GRPO on no-reference image quality across instruction-based color retouching and reference-based color transfer. We compare Flux.1 Kontext with VLM Connector (baseline), UniColorEdit, Flow GRPO, and Color GRPO using NIQE, MUSIQ, and MANIQA. Best results are highlighted in \textcolor{red}{\textbf{red}}.}

\small
\renewcommand{\arraystretch}{1.15}
\setlength{\tabcolsep}{2pt}

\begin{tabular*}{\columnwidth}{
@{\extracolsep{\fill}}
lccc
@{}
}
\toprule

\textbf{Method}
& \textbf{NIQE}$\downarrow$
& \textbf{MUSIQ}$\uparrow$
& \textbf{MANIQA}$\uparrow$ \\
\midrule

\multicolumn{4}{c}{
\textbf{Instruction-Based Color Retouching}
} \\
\midrule

Baseline
& 4.5979
& 57.4878
& 0.3299 \\

UniColorEdit
& 4.2150
& 61.3300
& 0.3525 \\

UniColorEdit w/ Flow GRPO
& 4.2035
& 61.3551
& 0.3525 \\

UniColorEdit w/ Color GRPO
& \textcolor{red}{\textbf{4.0760}}
& \textcolor{red}{\textbf{62.6800}}
& \textcolor{red}{\textbf{0.3641}} \\

\midrule

\multicolumn{4}{c}{
\textbf{Reference-Based Color Transfer}
} \\
\midrule

Baseline
& 4.2011
& 59.5686
& 0.3346 \\

UniColorEdit
& 3.8430
& 63.0200
& 0.3577 \\

UniColorEdit w/ Flow GRPO
& 3.8401
& 62.7791
& 0.3564 \\

UniColorEdit w/ Color GRPO
& \textcolor{red}{\textbf{3.8050}}
& \textcolor{red}{\textbf{63.6300}}
& \textcolor{red}{\textbf{0.3630}} \\

\bottomrule
\end{tabular*}

\label{tab:grpo_sft_comparison}
\end{table}

\subsection{Ablation Study}

\subsubsection{Backbone Selection}
We first investigate the diffusion backbone and conditioning strategy. As shown in Table~\ref{tab:ablation_unified}, FLUX.1 Kontext provides a stronger foundation than Qwen-Image, particularly for reference-based transfer. VLM-based conditioning further improves structural preservation and perceptual consistency. Specifically, replacing the original CLIP~\cite{radford2021learning} and T5~\cite{raffel2020exploring} conditioning with Qwen2.5-VL, using a trainable connector to project multimodal features into the DiT conditioning space, consistently improves both tasks.

\subsubsection{Expert Parameterization}
We compare different LoRA configurations in Table~\ref{tab:ablation_unified}. MoE-LoRA improves instruction-based retouching over Single-LoRA, while TRE-LoRA achieves better reference-based transfer through shared and task-specific expert routing. However, its retouching performance remains limited without additional regularization. Notably, TRE-LoRA achieves better performance with fewer active parameters, combining a shared expert ($r_{\mathrm{sh}}=64$) with one task-specific expert ($r_q=32$), resulting in an active rank of 96.

\subsubsection{Retouching-Oriented Dispersive Regularization}
We investigate the effectiveness of operation-aware dispersive regularization across different expert architectures. As shown in Table~\ref{tab:ablation_unified}, adding regularization to TRE-LoRA consistently improves both retouching and transfer performance, indicating that operation-aware feature learning benefits not only the retouching branch but also cross-task knowledge sharing. Moreover, TRE-LoRA with dispersive regularization outperforms its MoE-LoRA counterpart across all five metrics on both tasks, demonstrating the advantage of combining task-specific routing with operation-aware representation learning. These results highlight the complementary roles of expert specialization and dispersive regularization in unified color editing.
\subsubsection{Color GRPO Optimization}
We further investigate whether Color GRPO improves perceptual quality beyond reference-based evaluation. As shown in Table~\ref{tab:ablation_unified}, Color GRPO consistently improves all five reference-based metrics across both tasks. We additionally evaluate no-reference image quality using NIQE~\cite{mittal2013making}, MUSIQ~\cite{ke2021musiq}, and MANIQA~\cite{yang2022maniqa}, as reported in Table~\ref{tab:grpo_sft_comparison}. While standard Flow GRPO provides only marginal or inconsistent improvements over SFT, Color GRPO achieves the best results across all three metrics for both tasks. In particular, it improves both perceptual quality and naturalness, indicating that its color-aware optimization enhances visual quality beyond reference matching. These findings demonstrate the advantage of disentangled color optimization over standard policy optimization.

%% file: sec/5_conclusion.tex
\section{Conclusion}
We presented UniColorEdit, a unified framework for instruction-based color retouching and reference-based color transfer. By integrating multimodal conditioning with TRE-LoRA, UniColorEdit enables shared color knowledge learning while mitigating cross-task interference. Retouching-oriented dispersive regularization further enhances operation-aware representations, while Color GRPO disentangles color-related and residual variations for targeted preference optimization. Extensive experiments demonstrate state-of-the-art overall performance across both tasks, achieving improved color fidelity, content preservation, and perceptual image quality. These results highlight the effectiveness of jointly modeling diverse color editing tasks within a unified architecture, offering a flexible and scalable solution for controllable image color manipulation. Furthermore, UniColorEdit provides a promising foundation for extending unified color editing toward more complex photographic enhancement scenarios.

%% file: UniColorEdit_CVPR.bib
@String(CVPR   = {CVPR})

@String(ICCV   = {ICCV})

@String(NIPS   = {NeurIPS})

@String(ICLR   = {ICLR})

@String(IJCAI  = {IJCAI})

@String(AAAI   = {AAAI})

@inproceedings{brooks2023instructpix2pix,
  title     = {{InstructPix2Pix}: Learning to Follow Image Editing Instructions},
  author    = {Brooks, Tim and Holynski, Aleksander and Efros, Alexei A.},
  booktitle = CVPR,
  pages     = {18392--18402},
  year      = {2023}
}

@misc{zhang2025icedit,
  title        = {In-Context Edit: Enabling Instructional Image Editing with In-Context Generation in Large Scale Diffusion Transformer},
  author       = {Zhang, Zechuan and Xie, Ji and Lu, Yu and Yang, Zongxin and Yang, Yi},
  howpublished = {arXiv preprint arXiv:2504.20690},
  year         = {2025}
}

@misc{wu2025qwenimage,
  title        = {{Qwen-Image} Technical Report},
  author       = {Wu, Chenfei and Li, Jiahao and Zhou, Jingren and Lin, Junyang and Gao, Kaiyuan and Yan, Kun and Yin, Sheng-ming and Bai, Shuai and Xu, Xiao and Chen, Yilei and Chen, Yuxiang and Tang, Zecheng and Zhang, Zekai and Wang, Zhengyi and Yang, An and Yu, Bowen and Cheng, Chen and Liu, Dayiheng and Li, Deqing and Zhang, Hang and Meng, Hao and Wei, Hu and Ni, Jingyuan and Chen, Kai and Cao, Kuan and Peng, Liang and Qu, Lin and Wu, Minggang and Wang, Peng and Yu, Shuting and Wen, Tingkun and Feng, Wensen and Xu, Xiaoxiao and Wang, Yi and Zhang, Yichang and Zhu, Yongqiang and Wu, Yujia and Cai, Yuxuan and Liu, Zenan},
  howpublished = {arXiv preprint arXiv:2508.02324},
  year         = {2025}
}

@misc{blackforestlabs2025fluxkontext,
  title        = {{FLUX.1 Kontext}: Flow Matching for In-Context Image Generation and Editing in Latent Space},
  author       = {{Black Forest Labs} and Batifol, Stephen and Blattmann, Andreas and Boesel, Frederic and Consul, Saksham and Diagne, Cyril and Dockhorn, Tim and English, Jack and English, Zion and Esser, Patrick and Kulal, Sumith and Lacey, Kyle and Levi, Yam and Li, Cheng and Lorenz, Dominik and M{\"u}ller, Jonas and Podell, Dustin and Rombach, Robin and Saini, Harry and Sauer, Axel and Smith, Luke},
  howpublished = {arXiv preprint arXiv:2506.15742},
  year         = {2025}
}

@inproceedings{wu2026retouchiq,
  title     = {{RetouchIQ}: {MLLM} Agents for Instruction-Based Image Retouching with Generalist Reward},
  author    = {Wu, Qiucheng and Shi, Jing and Jenni, Simon and Kafle, Kushal and Wang, Tianyu and Chang, Shiyu and Zhao, Handong},
  booktitle = CVPR,
  pages     = {12279--12288},
  year      = {2026}
}

@misc{lin2025jarvisart,
  title        = {{JarvisArt}: Liberating Human Artistic Creativity via an Intelligent Photo Retouching Agent},
  author       = {Lin, Yunlong and Lin, Zixu and Lin, Kunjie and Bai, Jinbin and Pan, Panwang and Li, Chenxin and Chen, Haoyu and Wang, Zhongdao and Ding, Xinghao and Li, Wenbo and Yan, Shuicheng},
  howpublished = {arXiv preprint arXiv:2506.17612},
  year         = {2025}
}

@misc{lin2025jarvisevo,
  title        = {{JarvisEvo}: Towards a Self-Evolving Photo Editing Agent with Synergistic Editor-Evaluator Optimization},
  author       = {Lin, Yunlong and Wang, Linqing and Lin, Kunjie and Lin, Zixu and Gong, Kaixiong and Li, Wenbo and Lin, Bin and Li, Zhenxi and Zhang, Shiyi and Peng, Yuyang and Dai, Wenxun and Ding, Xinghao and Wang, Chunyu and Lu, Qinglin},
  howpublished = {arXiv preprint arXiv:2511.23002},
  year         = {2025}
}

@misc{ma2026acetone,
  title        = {{Acetone}: Bridging Words and Colors for Conditional Image Grading},
  author       = {Ma, Tianren and Liao, Mingxiang and Zhang, Xijin and Ye, Qixiang},
  howpublished = {arXiv preprint arXiv:2604.00530},
  year         = {2026}
}

@misc{gong2025salut,
  title        = {{SA-LUT}: Spatial Adaptive 4D Look-Up Table for Photorealistic Style Transfer},
  author       = {Gong, Zerui and Wu, Zhonghua and Tao, Qingyi and Li, Qinyue and Loy, Chen Change},
  howpublished = {arXiv preprint arXiv:2506.13465},
  year         = {2025}
}

@misc{yan2026reference,
  title        = {Towards High-Resolution and Disentangled Reference-Based Sketch Colorization},
  author       = {Yan, Dingkun and Wang, Xinrui and Wang, Ru and Li, Zhuoru and Yu, Jinze and Iwasawa, Yusuke and Matsuo, Yutaka and Guo, Jiaxian},
  howpublished = {arXiv preprint arXiv:2603.05971},
  year         = {2026}
}

@misc{liu2025manganinja,
  title        = {{MangaNinja}: Line Art Colorization with Precise Reference Following},
  author       = {Liu, Zhiheng and Cheng, Ka Leong and Chen, Xi and Xiao, Jie and Ouyang, Hao and Zhu, Kai and Liu, Yu and Shen, Yujun and Chen, Qifeng and Luo, Ping},
  howpublished = {arXiv preprint arXiv:2501.08332},
  year         = {2025}
}

@misc{he2026stylegallery,
  title        = {{StyleGallery}: Training-Free and Semantic-Aware Personalized Style Transfer from Arbitrary Image References},
  author       = {He, Boyu and Ye, Yunfan and Liu, Chang and Wu, Weishang and Liu, Fang and Cai, Zhiping},
  howpublished = {arXiv preprint arXiv:2603.10354},
  year         = {2026}
}

@misc{shang2025scsa,
  title        = {{SCSA}: A Plug-and-Play Semantic Continuous-Sparse Attention for Arbitrary Semantic Style Transfer},
  author       = {Shang, Chunnan and Wang, Zhizhong and Wang, Hongwei and Meng, Xiangming},
  howpublished = {arXiv preprint arXiv:2503.04119},
  year         = {2025}
}

@inproceedings{hu2022lora,
  title     = {{LoRA}: Low-Rank Adaptation of Large Language Models},
  author    = {Hu, Edward J. and Shen, Yelong and Wallis, Phillip and Allen-Zhu, Zeyuan and Li, Yuanzhi and Wang, Shean and Wang, Lu and Chen, Weizhu},
  booktitle = ICLR,
  year      = {2022}
}

@misc{shao2024deepseekmath,
  title        = {{DeepSeekMath}: Pushing the Limits of Mathematical Reasoning in Open Language Models},
  author       = {Shao, Zhihong and Wang, Peiyi and Zhu, Qihao and Xu, Runxin and Song, Junxiao and Bi, Xiao and Zhang, Haowei and Zhang, Mingchuan and Li, Y. K. and Wu, Y. and Guo, Daya},
  howpublished = {arXiv preprint arXiv:2402.03300},
  year         = {2024}
}

@inproceedings{liu2025flowgrpo,
  title     = {{Flow-GRPO}: Training Flow Matching Models via Online Reinforcement Learning},
  author    = {Liu, Jie and Liu, Gongye and Liang, Jiajun and Li, Yangguang and Liu, Jiaheng and Wang, Xintao and Wan, Pengfei and Zhang, Di and Ouyang, Wanli},
  booktitle = NIPS,
  volume    = {38},
  pages     = {40783--40818},
  year      = {2025}
}

@misc{yu2025smartgrpo,
  title        = {{Smart-GRPO}: Smartly Sampling Noise for Efficient Reinforcement Learning of Flow-Matching Models},
  author       = {Yu, Benjamin and Liu, Jackie and Cui, Justin},
  howpublished = {arXiv preprint arXiv:2510.02654},
  year         = {2025}
}

@inproceedings{xu2023imagereward,
  title     = {{ImageReward}: Learning and Evaluating Human Preferences for Text-to-Image Generation},
  author    = {Xu, Jiazheng and Liu, Xiao and Wu, Yuchen and Tong, Yuxuan and Li, Qinkai and Ding, Ming and Tang, Jie and Dong, Yuxiao},
  booktitle = NIPS,
  volume    = {36},
  year      = {2023}
}

@misc{cao2025unipercept,
  title        = {{UniPercept}: Towards Unified Perceptual-Level Image Understanding across Aesthetics, Quality, Structure, and Texture},
  author       = {Cao, Shuo and Li, Jiayang and Li, Xiaohui and Pu, Yuandong and Zhu, Kaiwen and Gao, Yuanting and Luo, Siqi and Xin, Yi and Qin, Qi and Zhou, Yu and Chen, Xiangyu and Zhang, Wenlong and Fu, Bin and Qiao, Yu and Liu, Yihao},
  howpublished = {arXiv preprint arXiv:2512.21675},
  year         = {2025}
}

@inproceedings{pitie2005ndimensional,
  title     = {N-Dimensional Probability Density Function Transfer and Its Application to Color Transfer},
  author    = {Piti{\'e}, Fran{\c{c}}ois and Kokaram, Anil C. and Dahyot, Rozenn},
  booktitle = ICCV,
  pages     = {1434--1439},
  doi       = {10.1109/ICCV.2005.166},
  year      = {2005}
}

@article{pitie2007automated,
  title   = {Automated Colour Grading Using Colour Distribution Transfer},
  author  = {Piti{\'e}, Fran{\c{c}}ois and Kokaram, Anil C. and Dahyot, Rozenn},
  journal = {Computer Vision and Image Understanding},
  volume  = {107},
  number  = {1--2},
  pages   = {123--137},
  year    = {2007}
}

@inproceedings{larchenko2025color,
  title     = {Color Transfer with Modulated Flows},
  author    = {Larchenko, Maria and Lobashev, Alexander and Guskov, Dmitry and Palyulin, Vladimir Vladimirovich},
  booktitle = AAAI,
  volume    = {39},
  pages     = {4464--4472},
  doi       = {10.1609/aaai.v39i4.32470},
  year      = {2025}
}

@inproceedings{moran2020deeplpf,
  title     = {{DeepLPF}: Deep Local Parametric Filters for Image Enhancement},
  author    = {Moran, Sean and Marza, Pierre and McDonagh, Steven and Parisot, Sarah and Slabaugh, Gregory},
  booktitle = CVPR,
  pages     = {12826--12835},
  doi       = {10.1109/CVPR42600.2020.01284},
  year      = {2020}
}

@misc{ye2023ipadapter,
  title        = {{IP-Adapter}: Text-Compatible Image Prompt Adapter for Text-to-Image Diffusion Models},
  author       = {Ye, Hu and Zhang, Jun and Liu, Sibo and Han, Xiao and Yang, Wei},
  howpublished = {arXiv preprint arXiv:2308.06721},
  year         = {2023}
}

@misc{lin2024ctrlx,
  title        = {{Ctrl-X}: Controlling Structure and Appearance for Text-to-Image Generation without Guidance},
  author       = {Lin, Kuan Heng and Mo, Sicheng and Klingher, Ben and Mu, Fangzhou and Zhou, Bolei},
  howpublished = {arXiv preprint arXiv:2406.07540},
  year         = {2024}
}

@inproceedings{kirstain2023pickapic,
  title     = {Pick-a-Pic: An Open Dataset of User Preferences for
               Text-to-Image Generation},
  author    = {Kirstain, Yuval and Polyak, Adam and Singer, Uriel
               and Matiana, Shahbuland and Penna, Joe and Levy, Omer},
  booktitle = NIPS,
  volume    = {36},
  year      = {2023}
}

@misc{deng2026densegrpo,
  title         = {{DenseGRPO}: From Sparse to Dense Reward for Flow
                   Matching Model Alignment},
  author        = {Deng, Haoyou and Yan, Keyu and Mao, Chaojie
                   and Wang, Xiang and Liu, Yu and Gao, Changxin
                   and Sang, Nong},
  year          = {2026},
  eprint        = {2601.20218},
  archivePrefix = {arXiv}
}

@inproceedings{ma2026x2edit,
  title     = {{X2Edit}: Revisiting Arbitrary-Instruction Image Editing Through Self-Constructed Data and Task-Aware Representation Learning},
  author    = {Ma, Jian and Zhu, Xujie and Pan, Zihao and Peng, Qirong and Guo, Xu and Chen, Chen and Lu, Haonan},
  booktitle = AAAI,
  volume    = {40},
  number    = {10},
  pages     = {7764--7772},
  year      = {2026},
  doi       = {10.1609/aaai.v40i10.37719}
}

@inproceedings{radford2021learning,
  title     = {Learning Transferable Visual Models from Natural
               Language Supervision},
  author    = {Radford, Alec and Kim, Jong Wook and Hallacy, Chris
               and Ramesh, Aditya and Goh, Gabriel and Agarwal, Sandhini
               and Sastry, Girish and Askell, Amanda and Mishkin, Pamela
               and Clark, Jack and Krueger, Gretchen and Sutskever, Ilya},
  booktitle = {Proceedings of the 38th International Conference
               on Machine Learning},
  series    = {Proceedings of Machine Learning Research},
  volume    = {139},
  pages     = {8748--8763},
  year      = {2021},
  publisher = {PMLR}
}

@inproceedings{wei2025omniedit,
  title     = {{OmniEdit}: Building Image Editing Generalist Models Through Specialist Supervision},
  author    = {Wei, Cong and Xiong, Zheyang and Ren, Weiming and Du, Xinrun and Zhang, Ge and Chen, Wenhu},
  booktitle = ICLR,
  year      = {2025}
}

@inproceedings{zhang2023magicbrush,
  title     = {{MagicBrush}: A Manually Annotated Dataset for Instruction-Guided Image Editing},
  author    = {Zhang, Kai and Mo, Lingbo and Chen, Wenhu and Sun, Huan and Su, Yu},
  booktitle = NIPS,
  volume    = {36},
  pages     = {31428--31449},
  year      = {2023}
}

@misc{song2025omniconsistency,
  title         = {{OmniConsistency}: Learning Style-Agnostic Consistency from Paired Stylization Data},
  author        = {Song, Yiren and Liu, Cheng and Shou, Mike Zheng},
  year          = {2025},
  eprint        = {2505.18445},
  archivePrefix = {arXiv},
  primaryClass  = {cs.CV}
}

@inproceedings{yu2025anyedit,
  title     = {{AnyEdit}: Mastering Unified High-Quality Image Editing for Any Idea},
  author    = {Yu, Qifan and Chow, Wei and Yue, Zhongqi and Pan, Kaihang and Wu, Yang and Wan, Xiaoyang and Li, Juncheng and Tang, Siliang and Zhang, Hanwang and Zhuang, Yueting},
  booktitle = CVPR,
  year      = {2025}
}

@misc{ye2025imgedit,
  title         = {{ImgEdit}: A Unified Image Editing Dataset and Benchmark},
  author        = {Ye, Yang and He, Xianyi and Li, Zongjian and Lin, Bin and Yuan, Shenghai and Yan, Zhiyuan and Hou, Bohan and Yuan, Li},
  year          = {2025},
  eprint        = {2505.20275},
  archivePrefix = {arXiv},
  primaryClass  = {cs.CV}
}

@inproceedings{li2023filmset,
  title     = {A Large-Scale Film Style Dataset for Learning Multi-Frequency Driven Film Enhancement},
  author    = {Li, Zinuo and Chen, Xuhang and Wang, Shuqiang and Pun, Chi-Man},
  booktitle = IJCAI,
  pages     = {1160--1168},
  year      = {2023},
  doi       = {10.24963/ijcai.2023/129}
}

@misc{deng2026tone,
  title         = {Towards In-Context Tone Style Transfer with a Large-Scale Triplet Dataset},
  author        = {Deng, Yuhai and She, Huimin and Shen, Wei and Li, Meng and Wu, Ruoxi and Yuan, Lunxi and Li, Xiang},
  year          = {2026},
  eprint        = {2604.16114},
  archivePrefix = {arXiv},
  primaryClass  = {cs.CV}
}

@inproceedings{loshchilov2019adamw,
  title     = {Decoupled Weight Decay Regularization},
  author    = {Loshchilov, Ilya and Hutter, Frank},
  booktitle = ICLR,
  year      = {2019}
}

@inproceedings{zhang2018lpips,
  title     = {The Unreasonable Effectiveness of Deep Features as a Perceptual Metric},
  author    = {Zhang, Richard and Isola, Phillip and Efros, Alexei A. and Shechtman, Eli and Wang, Oliver},
  booktitle = CVPR,
  pages     = {586--595},
  year      = {2018},
  doi       = {10.1109/CVPR.2018.00068}
}

@article{sharma2005ciede2000,
  title   = {The {CIEDE2000} Color-Difference Formula: Implementation Notes, Supplementary Test Data, and Mathematical Observations},
  author  = {Sharma, Gaurav and Wu, Wencheng and Dalal, Edul N.},
  journal = {Color Research \& Application},
  volume  = {30},
  number  = {1},
  pages   = {21--30},
  year    = {2005},
  doi     = {10.1002/col.20070}
}

@inproceedings{heusel2017fid,
  title     = {{GANs} Trained by a Two Time-Scale Update Rule Converge to a Local Nash Equilibrium},
  author    = {Heusel, Martin and Ramsauer, Hubert and Unterthiner, Thomas and Nessler, Bernhard and Hochreiter, Sepp},
  booktitle = NIPS,
  volume    = {30},
  pages     = {6626--6637},
  year      = {2017}
}

@article{zhao2026rali,
  title={Reasoning as Representation: Rethinking Visual Reinforcement Learning in Image Quality Assessment},
  author={Zhao, Shijie and Zhang, Xuanyu and Li, Weiqi and Li, Junlin and Zhang, Li and Xue, Tianfan and Zhang, Jian},
  journal={arXiv preprint arXiv:2510.11369},
  year={2025}
}

@misc{laion2022aesthetic,
  title={{LAION-Aesthetics Predictor V1}},
  author={{LAION-AI}},
  year={2022},
  howpublished={\url{https://github.com/LAION-AI/aesthetic-predictor}},
  note={Accessed: 2026-11-12}
}

@article{bai2025qwen2p5vl,
  title={{Qwen2.5-VL Technical Report}},
  author={Bai, Shuai and Chen, Keqin and Liu, Xuejing and others},
  journal={arXiv preprint arXiv:2502.13923},
  year={2025}
}

@inproceedings{he2024ms-swd,
  title={Multiscale Sliced {Wasserstein} Distances as Perceptual Color Difference Measures},
  author={He, Jiaqi and Wang, Zhihua and Wang, Leon and Liu, Tsein-I and Fang, Yuming and Sun, Qilin and Ma, Kede},
  booktitle={European Conference on Computer Vision},
  pages={1--18},
  year={2024},
  url={https://arxiv.org/abs/2407.10181}
}

@misc{flux-2-2025,
    author={Black Forest Labs},
    title={{FLUX.2: Frontier Visual Intelligence}},
    year={2025},
    howpublished={\url{https://bfl.ai/blog/flux-2}},
}

@InProceedings{Heitz_2021_CVPR,
    author = {Heitz, Eric and Vanhoey, Kenneth and Chambon, Thomas and Belcour, Laurent},
    title = {A Sliced Wasserstein Loss for Neural Texture Synthesis},
    booktitle = {Proceedings of the IEEE/CVF Conference on Computer Vision and Pattern Recognition (CVPR)},
    month = {June},
    year = {2021},
    pages = {9412--9420}
}

@article{mittal2013making,
  author={Mittal, Anish and Soundararajan, Rajiv and Bovik, Alan C.},
  title={Making a Completely Blind Image Quality Analyzer},
  journal={IEEE Signal Processing Letters},
  volume={20},
  number={3},
  pages={209--212},
  year={2013}
}

@InProceedings{ke2021musiq,
  author={Ke, Junjie and Wang, Qifei and Wang, Yilin and Milanfar, Peyman and Yang, Feng},
  title={MUSIQ: Multi-scale Image Quality Transformer},
  booktitle={Proceedings of the IEEE/CVF International Conference on Computer Vision},
  year={2021},
  pages={5148--5157}
}

@InProceedings{yang2022maniqa,
  author={Yang, Sidi and Wu, Tianhe and Shi, Shuwei and Lao, Shanshan and Gong, Yuan and Cao, Mingdeng and Wang, Jiahao and Yang, Yujiu},
  title={MANIQA: Multi-Dimension Attention Network for No-Reference Image Quality Assessment},
  booktitle={Proceedings of the IEEE/CVF Conference on Computer Vision and Pattern Recognition Workshops},
  year={2022},
  pages={1191--1200}
}

@article{raffel2020exploring,
    author = {Raffel, Colin and Shazeer, Noam and Roberts, Adam and Lee, Katherine and Narang, Sharan and Matena, Michael and Zhou, Yanqi and Li, Wei and Liu, Peter J.},
    title = {Exploring the Limits of Transfer Learning with a Unified Text-to-Text Transformer},
    journal = {Journal of Machine Learning Research},
    volume = {21},
    number = {140},
    pages = {1--67},
    year = {2020}
}

@inproceedings{wu2024mole,
  title     = {Mixture of {LoRA} Experts},
  author    = {Wu, Xun and Huang, Shaohan and Wei, Furu},
  booktitle = {International Conference on Learning Representations (ICLR)},
  year      = {2024}
}

@article{chen2025seedream,
  title={Seedream 4.0: Toward Next-generation Multimodal Image Generation},
  author={{Team Seedream} and Chen, Yunpeng and Gao, Yu and others},
  journal={arXiv preprint arXiv:2509.20427},
  year={2025}
}

@misc{google2026nanobanana2,
  author       = {{Google DeepMind}},
  title        = {Nano Banana 2: Combining Pro Capabilities
                  with Lightning-Fast Speed},
  year         = {2026},
  month        = feb,
  howpublished = {Google Blog},
  url          = {https://blog.google/innovation-and-ai/technology/ai/nano-banana-2/}
}
